\documentclass[11pt]{article}

\usepackage[preprint]{acl}
\usepackage{times}
\usepackage{latexsym}
\usepackage[T1]{fontenc}
\usepackage[utf8]{inputenc}
\usepackage{microtype}
\usepackage{inconsolata}
\usepackage{graphicx}
\usepackage{placeins}

\title{%
  \texorpdfstring{\raisebox{-.420em}[.90em]{\includegraphics[height=1.67em]{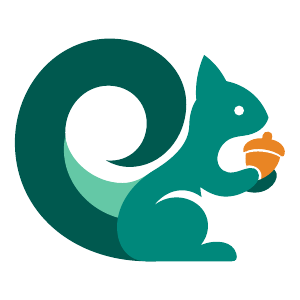}}\kern.18em}{}%
  QuotaAccept: Exact and Optimal Sequential Verification for~Multi-Candidate~Speculative~Decoding}
\author{%
  \normalsize Zhi-Kai Chen\textsuperscript{1,2}\quad
  Mo-Han Ding\textsuperscript{3}\quad
  Wen-Hao Guo\textsuperscript{1,2}\quad
  De-Chuan Zhan\textsuperscript{1,2}\quad
  Han-Jia Ye\textsuperscript{1,2}\\[0.35em]
  \normalfont\small\textsuperscript{1}\,School of Artificial Intelligence, Nanjing University, China\\
  \normalfont\small\textsuperscript{2}\,National Key Laboratory for Novel Software Technology, Nanjing University, China\\
  \normalfont\small\textsuperscript{3}\,University of Warwick}

\usepackage{amsmath}
\usepackage{amssymb}
\usepackage{amsthm}
\usepackage{mathtools}
\usepackage{booktabs}
\usepackage{array}
\usepackage{algorithm}
\usepackage{algpseudocode}

\theoremstyle{plain}
\newtheorem{theorem}{Theorem}
\newtheorem{lemma}[theorem]{Lemma}
\newtheorem{proposition}[theorem]{Proposition}

\theoremstyle{definition}
\newtheorem{definition}[theorem]{Definition}
\theoremstyle{remark}

\newcommand{\Vocab}{\mathcal{V}}                 
\newcommand{\pos}[1]{\left[#1\right]_{+}}        
\newcommand{\TV}{\mathrm{TV}}                    
\newcommand{\xqa}{x_{\mathrm{QA}}}               
\newcommand{\bqa}{\beta_{\mathrm{QA}}}           
\newcommand{\brrs}{\beta_{\mathrm{RRS}}}         
\newcommand{\bkseq}{\beta_{\mathrm{KSEQ}}}       
\newcommand{\boptimal}{\beta_{\mathrm{optimal}}} 
\newcommand{\crrs}{c^{\mathrm{RRS}}}             
\newcommand{\Errs}{E}                            
\newcommand{\Dbar}{\bar{D}}                      

\newcommand{\restatedname}{}
\theoremstyle{plain}
\newtheorem*{restatedinner}{\restatedname}

\begin{document}
\maketitle
\begin{abstract}
Autoregressive decoding generates one token at a time, limiting the speed of language model inference.
In speculative decoding, a smaller model drafts tokens, and the target model verifies them in parallel.
Acceptance and correction rules preserve the target distribution.
In multi-candidate speculative decoding, the draft model independently samples a group of candidates for the next token, and accepting any one of them lets decoding continue along its draft branch.
We aim to maximize the probability that at least one candidate in this group is accepted when the verifier must decide on each candidate before inspecting the next.
Considering all candidates jointly can require solving a multidimensional convex optimization problem at each new prefix, eroding the gains from accepting more tokens.
We introduce QuotaAccept, which treats each token's target probability as a quota shared across checks.
It uses one-dimensional root finding to determine how much of each quota to reserve for later checks.
We prove that QuotaAccept achieves the highest acceptance probability among all sequential verifiers that exactly preserve the target distribution.
In our main SpecBench evaluation across three model pairs, QuotaAccept accepts 6.2\% to 13.8\% more draft tokens per round than SpecInfer.
Our code is available at \url{https://github.com/Czzzk/QuotaAccept}.
\end{abstract}

\section{Introduction}

Large language models (LLMs) excel at tasks such as question answering and translation \citep{brown2020language}.
However, high inference latency can limit their use in interactive applications \citep{pope2023efficiently}.
A key bottleneck is autoregressive decoding, in which the model generates one token at a time, conditioning each prediction on the prompt and previously generated tokens \citep{bengio2003neural}.
Generating $n$ tokens therefore requires $n$ sequential forward passes.

Speculative decoding reduces the number of forward passes through the target model while preserving its sampling distribution \citep{leviathan2023fast,chen2023accelerating}.
In each round, a smaller draft model proposes a short sequence of tokens.
The target model then computes the conditional probabilities of all draft tokens in parallel using a single forward pass \citep{vaswani2017attention,stern2018blockwise}.
A verifier checks the tokens in order using the probabilities assigned by both models.
Each round produces the accepted prefix followed by one more token, either a correction at the first rejection or a sample from the target model if the entire draft is accepted.

With one candidate per position, rejecting a token ends the round because the rest of the draft depends on it.
Multi-candidate speculative decoding offers a group of alternatives for the next token \citep{yang2026multicandidate}.
In our setting, the draft model samples these candidates independently at the same prefix.
Each candidate can have its own continuation, forming a tree that the target model verifies in parallel \citep{cai2024medusa,svirschevski2024specexec}.
If the verifier rejects the entire group, it draws a fallback token and ends the round.
Once a candidate is accepted, verification continues along its branch without another forward pass.

More candidates give the verifier more opportunities to accept a draft token.
However, these opportunities are constrained by the need to preserve the target distribution.
The total probability of accepting a given token across all checks therefore cannot exceed its target probability.
Accepting a token more often at early checks leaves less probability available for accepting it later.
Conversely, reserving more probability for later checks reduces the chance of accepting the current candidate.
The challenge is to balance these effects to maximize the probability of accepting at least one candidate from the group.

A natural approach to this problem is to consider all candidates jointly and decide which one, if any, to accept.
To preserve the target distribution, the verifier must coordinate its choices across all possible candidate groups.
This leads to an optimal transport problem \citep{sun2023spectr}.
Although the optimal acceptance probability can be computed efficiently \citep{hu2025optimal}, constructing a verifier that attains it remains computationally challenging.
Recent work reformulates this problem as a multidimensional convex optimization problem \citep{thomas2026global}.
Since the draft and target distributions change with each new prefix, the verifier must repeatedly solve such optimization problems during decoding.
The resulting computational overhead can offset the speedup gained from accepting more draft tokens.

Can we simplify this optimization by making acceptance decisions sequentially?
A sequential verifier decides whether to accept each candidate before inspecting the next \citep{miao2024specinfer,sun2023spectr}.
Since the candidates are sampled independently, the next candidate still follows the original draft distribution after any sequence of rejections.
This property allows us to bound how much of each token's target probability later checks can use without considering all possible candidate combinations.
How much probability should the verifier reserve for these later checks to maximize the chance of accepting a candidate from the group?

\begin{figure*}[!t]
  \centering
  \includegraphics[width=\textwidth]{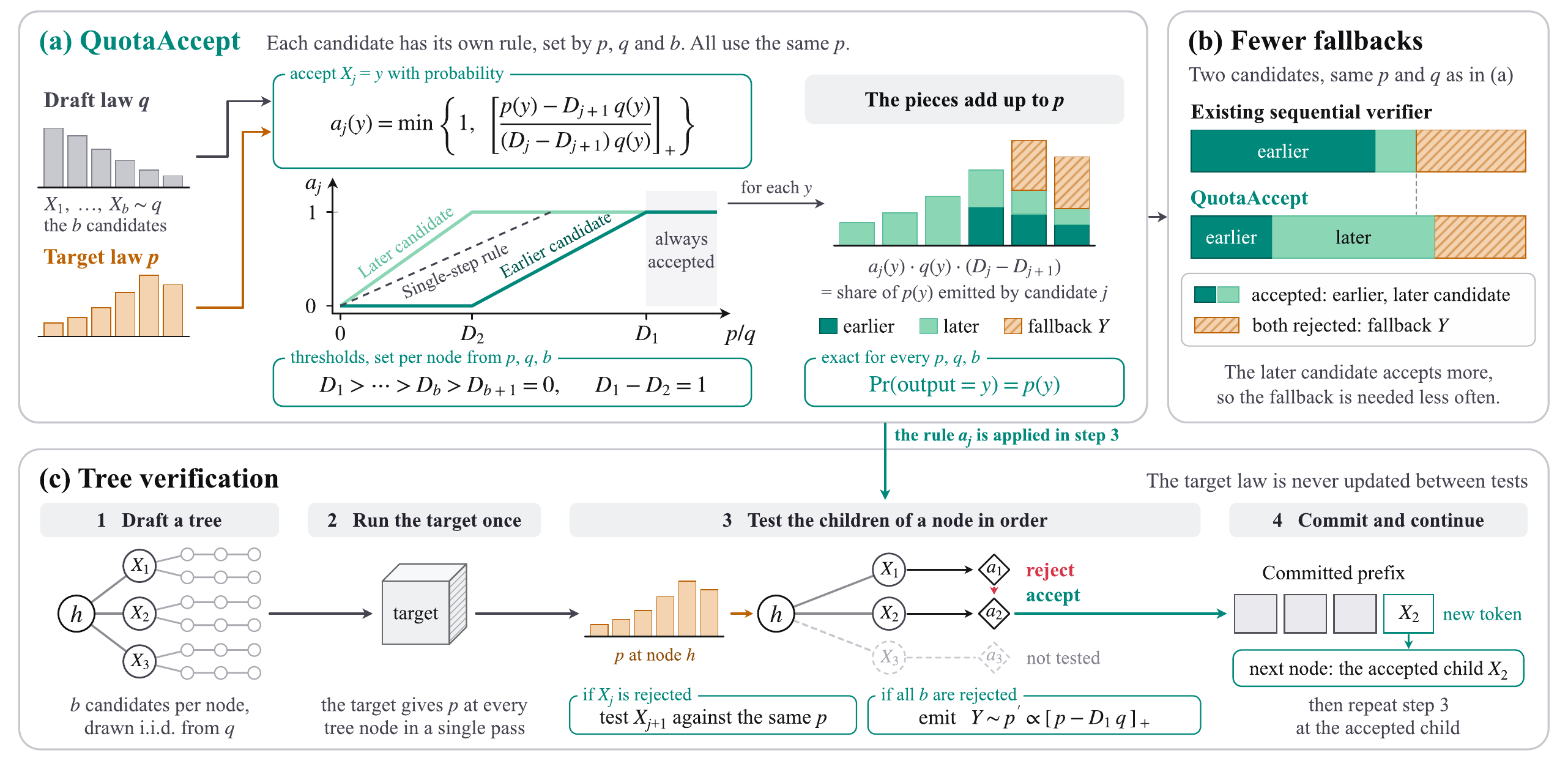}
  \caption{QuotaAccept in multi-candidate speculative decoding.
  (a) Position-specific thresholds determine how much of each token's target probability goes to each check and how much remains for fallback.
  (b) With two candidates, the gain in acceptance at the second check outweighs the loss at the first.
  (c) The target model verifies the tree in one pass. At each visited node, QuotaAccept tests the children in draw order and follows the first child it accepts.}
  \label{fig:overview}
\end{figure*}

We introduce QuotaAccept, an exact and optimal sequential verifier.
It treats each token's target probability as a shared quota and works backward from the last check to determine how much to reserve for later checks (Figure~\ref{fig:overview}).
We prove that QuotaAccept maximizes group acceptance probability among all exact sequential verifiers, including those that use the full history of rejected candidates.
All QuotaAccept thresholds are determined by a single scalar, the fallback probability.
Computing these thresholds therefore reduces to a one-dimensional root-finding problem.
Finally, we prove that applying QuotaAccept along the branches of a fixed-shape draft tree preserves the target model's distribution over complete sequences under our sampling protocol (Section~\ref{sec:tree}).

\begingroup\clubpenalty=10000
We find that the gap between optimal sequential and optimal joint verification is small in practice.
In our main SpecBench evaluation \citep{xia2024survey} across three model pairs, QuotaAccept falls only 0.29 to 1.11 percentage points short of the joint optimum in average first-step acceptance probability (Table~\ref{tab:node-gap}).
Meanwhile, verification accounts for approximately 1\% of the end-to-end generation time (Table~\ref{tab:verifier-runtime}).
This combination of high acceptance and low verification cost translates into throughput improvements of 2.77\% on OLMo~2, 2.42\% on Llama~3, and 3.89\% on OPT over K-SEQ, the fastest baseline (Table~\ref{tab:end-to-end}).\par
\endgroup

We summarize our three contributions below.
\begingroup
\setlength{\leftmargini}{1em}
\setlength{\topsep}{3pt}
\setlength{\parsep}{0pt}
\setlength{\itemsep}{2pt}
\renewcommand{\labelitemi}{$\bullet$}
\begin{itemize}
  \item We propose QuotaAccept, a sequential verifier that allocates each token's target probability across checks. A single scalar equation determines all acceptance thresholds.
  \item We prove that QuotaAccept maximizes group acceptance probability among all exact sequential verifiers and preserves the target sequence distribution under our draft-tree protocol.
  \item We quantify the gap between optimal sequential and joint acceptance rates and measure verification cost and end-to-end throughput across three model pairs at two temperatures.
\end{itemize}
\endgroup

\section{Related Work}
\label{sec:related}

\paragraph{Single-candidate speculative decoding.}
The draft model proposes a single continuation, and the target model verifies it in one pass \citep{leviathan2023fast,chen2023accelerating}.
The standard verifier checks tokens in order and samples a correction at the first rejection.
The round ends because the rest of the draft depends on the rejected token.
Block verification uses the entire draft to decide how long a prefix to accept \citep{sun2025block}, but each position still offers only one candidate.

\paragraph{Multi-candidate speculative decoding.}
A draft tree can offer several candidates for the next token at the same prefix \citep{yang2026multicandidate}.
SpecInfer organizes continuations proposed by small draft models into a token tree \citep{miao2024specinfer}.
Medusa combines predictions from additional decoding heads to form candidate paths \citep{cai2024medusa}.
SpecExec builds its tree from the most probable continuations under the draft model \citep{svirschevski2024specexec}.
The target model verifies all branches in parallel, allowing the verifier to accept another candidate after a rejection.

\paragraph{Optimal verification at a tree node.}
How often can a verifier accept one of these candidates while preserving the target distribution?
When the verifier sees all candidates at once, SpecTr formulates this problem as optimal transport \citep{sun2023spectr}.
Transport duality gives an efficient way to compute the optimal acceptance probability \citep{hu2025optimal}.
Constructing a verifier that attains this bound can be computationally expensive.
To reduce this cost, IS-LP uses a truncated linear program to select one candidate from each pair \citep{khisti2025multidraft}.
This pairwise approximation need not attain the optimal acceptance probability.
Sequential verifiers decide whether to accept each candidate before seeing the next.
K-SEQ, for example, applies the same scaled likelihood-ratio test at every check \citep{sun2023spectr}.
For i.i.d.\ candidates, we derive a tight upper bound on group acceptance for all exact sequential verifiers, including those that use the full history of rejections.
QuotaAccept attains this bound by computing position-specific thresholds once per node and testing each candidate in constant time.

\section{Preliminaries}

Fix a prefix $h$ and a vocabulary $\Vocab$.
Let $p(y)=P_{\mathrm{target}}(y\mid h)$ and $q(y)=P_{\mathrm{draft}}(y\mid h)$ denote the target and draft probabilities of the next token.
A verifier is \emph{exact} if its output $Z$ satisfies $\Pr(Z=y)=p(y)$ for every $y\in\Vocab$.

\paragraph{Single-candidate speculative decoding.}
Given $X\sim q$, the verifier accepts $X$ with probability $a(X)$.
It emits $X$ on acceptance and draws a correction from $p_{\mathrm{corr}}$ on rejection \citep{leviathan2023fast,chen2023accelerating}.
The single-step rule uses
\begin{equation}\label{eq:single-accept}
\begin{aligned}
a(X)&=\min\!\left\{1,\frac{p(X)}{q(X)}\right\},\\
p_{\mathrm{corr}}(y)&=\frac{\pos{p(y)-q(y)}}{\sum_{v\in\Vocab}\pos{p(v)-q(v)}},
\end{aligned}
\end{equation}
where $\pos{t}=\max\{t,0\}$.
Acceptance contributes $\min\{p(y),q(y)\}$ to the probability of emitting $y$, and correction supplies the remaining $\pos{p(y)-q(y)}$.
Together they give $p(y)$.
The overall acceptance probability is
\begin{equation}\label{eq:single-rate}
\beta_1=\mathbb{E}_{X\sim q}[a(X)]=\sum_{y\in\Vocab}\min\{p(y),q(y)\}.
\end{equation}
This is the maximum agreement probability over all couplings of $p$ and $q$ \citep[Proposition~4.7]{levin2017markov}.
Distillation \citep{zhou2024distillspec} and online adaptation \citep{liu2024online} aim to increase the overlap by bringing $q$ closer to $p$.

\paragraph{Multi-candidate speculative decoding.}
Given $h$, we draw $b$ candidates $X_1,\ldots,X_b$ independently from $q$ for the same position and retain duplicates.
Alternatives include sampling without replacement \citep{jeon2024recursive} and drawing from a sparse joint distribution \citep{sun2024spechub}.
Independence ensures that the next candidate still has law $q$ after any sequence of rejections.
A sequential verifier $\pi$ decides whether to accept $X_j$ using only $X_1,\ldots,X_j$ and independent private randomness $U$.
If check $j$ is the first to accept (event $A_j$), the verifier emits $X_j$ and follows its branch.
If all checks fail (event $T_{b+1}$), it draws a fallback token and ends the round.
The fallback distribution may depend on the entire group and $U$.
List-level coupling measures whether the output matches any candidate \citep{rowan2025list}.
We count only decisions that continue along a draft branch, so a matching fallback still counts as a rejection.

We maximize the probability of accepting a candidate from the group while preserving the target distribution,
\begin{equation}\label{eq:group-objective}
\begin{aligned}
\max_{\pi\ \mathrm{sequential}}\quad
&\beta(\pi)=\sum_{j=1}^b\Pr\nolimits_\pi(A_j)\\
\text{subject to}\quad
&\Pr\nolimits_\pi(Z=y)=p(y),\quad y\in\Vocab.
\end{aligned}
\end{equation}

\section{Motivation}\label{sec:motivation}

After an early rejection, the verifier can accept another candidate and follow its branch using the same target pass.
What makes later candidates harder to accept?
Consider SpecInfer's recursive rejection sampling \citep{miao2024specinfer} with independent draws from $q$ at a fixed prefix.

\paragraph{Residual drift.}
After each rejection, SpecInfer updates the current target distribution using Eq.~\eqref{eq:single-accept}.
The next check uses this residual distribution, while the next candidate still follows $q$.
We measure this \emph{residual drift} \citep{chen2026resispec} by the total variation distance between the target at each check and $q$.
At a fixed prefix, this distance equals the rejection probability given that the check is reached.

\paragraph{Early exhaustion of target probabilities.}
An exact verifier must divide each token's target probability among the checks and fallback,
\[
\underbrace{\sum_{j=1}^b \Pr(A_j,X_j=y)}_{\text{acceptance}}
+\underbrace{\Pr(T_{b+1},Z=y)}_{\text{fallback}}=p(y).
\]
SpecInfer assigns $\min\{p(y),q(y)\}$ to accepting $y$ at the first check.
When $p(y)\leq q(y)$, this exhausts $p(y)$.
The draft still proposes $y$ with probability $q(y)$, but no later check can accept it.

Viewing $p(y)$ as a shared \emph{quota} suggests reserving some of it for later checks.
A later check can use this quota only if the verifier reaches it and the candidate is $y$.
Reserving too much may sacrifice an early acceptance without gaining one later.
How much of each token's quota should we reserve to maximize group acceptance?

\section{QuotaAccept: Optimal Sequential Verification}\label{sec:method}

QuotaAccept tests candidates in draw order against the same $p$, lowering the thresholds at each check (Figure~\ref{fig:overview}a).
Its thresholds allocate each token's quota $p(y)$ backward, reserving as much as later checks can use.
In Figure~\ref{fig:overview}b, the second check gains more acceptance probability than the first loses, reducing fallback.
In Figure~\ref{fig:overview}c, the verifier rejects $X_1$, accepts $X_2$, and follows its branch.

\subsection{Sequential Verification}\label{sec:setting}

The target model verifies a fixed-shape draft tree in a single forward pass.
At each node with prefix $h$, the draft model independently samples candidates from $q(\cdot\mid h)$, retaining duplicates.
Since reaching a node depends only on its ancestors' candidates and verification decisions, its candidates remain i.i.d.\ upon arrival.
Under this protocol, applying an exact verifier with fresh, independent randomness at each node preserves the target sequence distribution (Lemma~\ref{lem:tree} in Appendix~\ref{app:tree}).\label{sec:tree}

We therefore focus on a single node with $b$ i.i.d.\ candidates $X_1,\ldots,X_b\sim q$.
Our optimality result covers all exact sequential verifiers, including those that adapt to previously rejected candidates (Appendix~\ref{app:notation}).

\begin{definition}[Sequential verifier]\label{def:sequential}
A \emph{sequential verifier} knows $p,q,b$ and has private randomness $U$ independent of the candidates.
Until it accepts a candidate, it \emph{tests} each $X_j$ in order using only $(X_1,\dots,X_j,U)$.
It emits the first accepted candidate or, if all are rejected, a \emph{fallback} token whose law may depend on $(X_1,\dots,X_b,U)$.
It is \emph{exact} if its output has law $p$.
Its acceptance probability is $\beta=1-x$, where $x$ is the probability of fallback.
A fallback matching a candidate does not count as acceptance.
\end{definition}

\subsection{The Rule}\label{sec:rule}

\paragraph{The quota bound.}
How much of $p(y)$ can we reserve for positions $j,\dots,b$?
For an exact sequential verifier, let $c_j$ be the probability of testing $X_j$ and $m_j(y)$ the probability of accepting $y$ at position $j$.
Exactness requires $\sum_i m_i(y)\le p(y)$.
Whether the verifier reaches $j$ depends only on earlier candidates and $U$.
Since $X_j$ is independent of both, $m_j(y)\le c_jq(y)$.
Let $\Dbar_j=\sum_{i=j}^b c_i$ be the expected number of tests in this suffix, with $\Dbar_{b+1}=0$.
For all $j,y$, we obtain (Lemma~\ref{lem:app-suffix})
\begin{equation}\label{eq:quota-bound}
\textstyle\sum_{i\ge j}m_i(y)\le\min\{p(y),\Dbar_j\,q(y)\}.
\end{equation}

\paragraph{Allocating the quota.}
We want later checks to use as much of each quota as \eqref{eq:quota-bound} allows.
We therefore seek a rule that attains this bound for every suffix and token.
Write $D_j$ for the rule's value of $\Dbar_j$, so $c_j=D_j-D_{j+1}$.
Subtracting the equality at $j+1$ from that at $j$ isolates the share of check $j$.
If a tested $X_j=y$ is accepted with probability $a_j(y)$, then
\begin{equation}\label{eq:pieces}
\begin{aligned}
c_j\,q(y)\,a_j(y)={}&\min\{p(y),D_j\,q(y)\}\\
&-\min\{p(y),D_{j+1}\,q(y)\}.
\end{aligned}
\end{equation}
To recover the conditional acceptance probability, we divide by $c_jq(y)$, the probability of testing $X_j$ and seeing $y$.
With $r(y)=p(y)/q(y)$ for $q(y)>0$ and $\pos{z}=\max\{z,0\}$, this gives
\begin{equation}\label{eq:accept}
a_j(y)=\min\Bigl\{1,\ \frac{\pos{r(y)-D_{j+1}}}{D_j-D_{j+1}}\Bigr\}.
\end{equation}
For $r(y)\le D_{j+1}$, later checks can use all of $p(y)$, so check $j$ rejects $y$.
For $r(y)\ge D_j$, checks $j,\dots,b$ can accept at most $D_jq(y)\le p(y)$ of $y$, so check $j$ accepts $y$; in between, acceptance rises linearly.
The expected test counts $D_j$ and $D_{j+1}$ thus act as thresholds on the ratio $r(y)$.
These thresholds decrease with $j$, while those of recursive rejection sampling (RRS) in SpecInfer \citep{miao2024specinfer} increase (Appendix~\ref{app:comparisons}).

\paragraph{Fallback.}
To preserve $p$, fallback must supply the mass left after acceptance.
Setting $j=1$ in \eqref{eq:quota-bound} with equality assigns $\min\{p(y),D_1q(y)\}$ to acceptance.
If all checks fail, we therefore sample from
\begin{equation}\label{eq:fallback}
p'(y)\propto\pos{p(y)-D_1\,q(y)}.
\end{equation}
If $x=0$, fallback never occurs and $p'$ is arbitrary.
Theorem~\ref{thm:exact} shows that this fallback restores $p$ exactly (Appendix~\ref{app:exactness}).

\subsection{Choosing the Thresholds}\label{sec:thresholds}

The thresholds must reproduce the test probabilities $c_j=D_j-D_{j+1}$ used in \eqref{eq:pieces}.
We can enforce this by summing \eqref{eq:quota-bound} over tokens.
For a suffix with $D$ expected tests, the acceptance bound $\Psi(D)$ and the excess above the quotas $\varphi(D)=D-\Psi(D)$ are
\begin{align}
\Psi(D)&=\textstyle\sum_{y}\min\{p(y),D\,q(y)\},\label{eq:psi}\\
\varphi(D)&=\textstyle\sum_y\pos{Dq(y)-p(y)}.\label{eq:phi}
\end{align}
To relate this bound to $x$, observe that every run reaching $j$ either accepts in the suffix or falls back.
The suffix therefore accounts for acceptance probability $c_j-x\le\Psi(\Dbar_j)$.
Substituting $c_j=\Dbar_j-\Dbar_{j+1}$ gives
\begin{equation}\label{eq:suffix}
\varphi(\Dbar_j)\le x+\Dbar_{j+1},\qquad j=1,\dots,b,
\end{equation}
for every exact sequential verifier (Lemma~\ref{lem:app-suffix}).

Attaining each token's bound requires equality in \eqref{eq:suffix}.
There are no tests after $b$, and the first test is certain, so our thresholds must satisfy
\begin{equation}\label{eq:thresholds}
\begin{aligned}
\varphi(D_j)&=x+D_{j+1},\qquad j=1,\dots,b,\\
D_{b+1}&=0,\qquad D_1-D_2=1.
\end{aligned}
\end{equation}

\paragraph{Solving for $x$.}
Each threshold depends on how much the later checks will use: check $j$ leaves tokens with $r(y)\le D_{j+1}$ to them.
We therefore start from the last check: for a trial fallback probability $x$, we set $D_{b+1}(x)=0$ and compute the thresholds backward from $j=b$ to $1$.
We invert $\varphi$ on its strictly increasing part, taking $\varphi^{-1}(0)$ to be its largest zero (Lemma~\ref{lem:app-psi}).
To ensure that the first candidate is always tested, we choose $x\in[0,1]$ so that $\Gamma(x)=0$, where
\begin{align}
D_j(x)&=\varphi^{-1}\bigl(x+D_{j+1}(x)\bigr),\label{eq:recursion}\\
\Gamma(x)&=D_1(x)-D_2(x)-1.\label{eq:gamma}
\end{align}

\begin{proposition}[Thresholds]\label{prop:thresholds}
$\Gamma$ is continuous and strictly increasing on $[0,1]$ with $\Gamma(0)\le0\le\Gamma(1)$, so it has a unique root $\xqa$.
The thresholds $D_j=D_j(\xqa)$ solve \eqref{eq:thresholds} with $x=\xqa$ and satisfy $D_1>\dots>D_b>0$.
\end{proposition}

Appendix~\ref{app:thresholds} proves Proposition~\ref{prop:thresholds}.
With $b=1$, there is no later check to reserve quota for.
Then $D_1=1$ gives the single-step rule and $\xqa=\TV(p,q)=\sum_y\pos{p(y)-q(y)}$, the total variation distance (Appendix~\ref{app:thresholds}).

Using $x$ as the unknown also serves two later steps.
It is the quantity we minimize, so the optimality proof below compares a smaller $x$ through the same backward recursion; and every trial $x$ satisfies all of \eqref{eq:thresholds} except $D_1-D_2=1$, so for an approximate root a corrected fallback restores exactness (Appendix~\ref{app:approx}).

\subsection{Exactness and Optimality}\label{sec:exactness}\label{sec:optimality}

To verify the allocation in \eqref{eq:pieces}, we check that QuotaAccept reaches each position with the predicted probability.

\begin{theorem}[Exactness]\label{thm:exact}
For all $p$, $q$ and $b\ge1$, QuotaAccept emits a token with law $p$.
It tests $X_j$ with probability $D_j-D_{j+1}$ and accepts a candidate from the group with probability $\bqa=1-\xqa=\Psi(D_1)$.
\end{theorem}

\begin{proof}[Proof sketch]
We track the probability left after each check.
Set $c_j=D_j-D_{j+1}$ for $j\le b$ and $c_{b+1}=\xqa$.
Then \eqref{eq:thresholds} and $\Psi(0)=0$ give $\Psi(D_j)=c_j-\xqa$ for $j\le b+1$.
If check $j$ is reached with probability $c_j$, summing \eqref{eq:pieces} over $y$ gives $\Psi(D_j)-\Psi(D_{j+1})=c_j-c_{j+1}$.
This leaves $c_{j+1}$ for the next check or fallback, proving the test probabilities by induction from $c_1=1$.

To recover the output law, sum \eqref{eq:pieces} over $j$.
The terms telescope to $\min\{p,D_1q\}$, and fallback adds $\xqa p'=\pos{p-D_1q}$, giving $p$.
\end{proof}

QuotaAccept fixes its thresholds in advance.
Could a verifier accept more often by adapting to the identities of rejected candidates?

\begin{theorem}[Optimality]\label{thm:optimal}
Every exact sequential verifier, including those whose decisions depend on rejected candidates or private randomness, has $\beta\le\bqa$.
\end{theorem}

\begin{proof}[Proof idea]
A lower fallback probability would force fewer expected tests in every suffix.
Indeed, suppose $x<\xqa$.
Working backwards from $\Dbar_{b+1}=D_{b+1}=0$, \eqref{eq:suffix} gives $\varphi(\Dbar_j)\le x+\Dbar_{j+1}<\xqa+D_{j+1}=\varphi(D_j)$, so $\Dbar_j<D_j$.
At $j=1$ this implies $1-x\le\Psi(\Dbar_1)\le\Psi(D_1)=1-\xqa$, a contradiction.
\end{proof}

The bound applies to RRS and to K-SEQ \citep{sun2023spectr} with an admissible scale $\gamma$ (Appendix~\ref{app:comparisons}).
Seeing all candidates lets a verifier attain the optimal acceptance probability $\boptimal$ \citep{hu2025optimal}.
Thus $\max\{\brrs,\bkseq\}\le\bqa\le\boptimal$, and either inequality can be strict for $b\ge2$ (Proposition~\ref{prop:comparisons}).
Appendices~\ref{app:exactness} and~\ref{app:optimality} prove Theorems~\ref{thm:exact} and~\ref{thm:optimal}.

\subsection{Computation}\label{sec:computation}

\begin{algorithm}[t]
\caption[QuotaAccept at one node]{QuotaAccept at one node.
The verifier tests candidates in order using position-specific thresholds.
If all are rejected, it samples a fallback token from the remaining quota.}
\label{alg:qa}
\small
\begin{algorithmic}[1]
\Require laws $p$, $q$; candidates $X_1,\dots,X_b\overset{\text{iid}}{\sim}q$ in draw order
\Ensure a token with law $p$
\State sort $r(y)$ for $q(y)>0$ and form prefix sums of $p,q$
\State $\xqa\gets$ root of $\Gamma$ on $[0,1]$ \Comment{Eq.~\eqref{eq:gamma}}
\State $D_{b+1}\gets0$; \textbf{for} $j=b,\dots,1$: $D_j\gets\varphi^{-1}(\xqa+D_{j+1})$
\For{$j=1,\dots,b$}
  \State $a\gets\min\bigl\{1,\pos{r(X_j)-D_{j+1}}/(D_j-D_{j+1})\bigr\}$
  \State with probability $a$: \Return $X_j$ \Comment{accept}
\EndFor
\State \Return $Y\sim p'\propto\pos{p-D_1q}$ \Comment{fallback}
\end{algorithmic}
\end{algorithm}

Algorithm~\ref{alg:qa} summarizes the rule.
Since verification follows one path, we compute thresholds only at visited internal nodes.
At each, sorting costs $O(|\Vocab|\log|\Vocab|)$, bisection $O(b\log|\Vocab|\log(1/\epsilon))$, and each test $O(1)$ (Appendix~\ref{app:computation}).
Using the upper endpoint of a bisection interval of width $\epsilon$ with the corrected fallback in Appendix~\ref{app:approx} preserves exactness and reduces acceptance by at most $\epsilon$.
Our implementation avoids most of this work.
One $O(|\Vocab|)$ pass groups tokens into buckets by $r$, from which we obtain intervals containing $\xqa$ and every $D_j$; a test needs the exact thresholds only when its uniform falls inside the corresponding interval.
When the remaining candidates are all the same token $y$ and $r(y)\ge\min\{1,D_b^+\}$, where $D_b^+$ is the upper end of the interval for $D_b$, we accept $y$ directly.
Both steps leave the output law unchanged (Appendix~\ref{app:lazy}).

\section{Experiments}\label{sec:experiments}

\subsection{Experimental setup}\label{sec:experiment-setup}

\paragraph{Data and models.}
We use the first-turn prompts from SpecBench \citep{xia2024survey}, covering dialogue, translation, summarization, mathematical reasoning, question answering, and retrieval-augmented generation.
We evaluate draft and target pairs from OLMo~2 \citep{olmo2025furious}, Llama~3 \citep{grattafiori2024llama3}, and OPT \citep{zhang2022opt}.
Table~\ref{tab:end-to-end} gives the model sizes.

\paragraph{Baselines.}
SpecInfer \citep{miao2024specinfer} updates the target distribution after each rejection.
K-SEQ \citep{sun2023spectr} uses one scale for all checks in a group.
IS-LP \citep{khisti2025multidraft} selects a candidate through a sequence of pairwise comparisons using a truncated linear program.
We run all four verifiers in the same decoding engine and measure speedup over target-only autoregressive decoding (AR) for each model and temperature.

\begin{table*}[!t]
\centering\small
\setlength{\tabcolsep}{1.5pt}
\begin{tabular*}{\textwidth}{@{\extracolsep{\fill}}ll*{3}{rrc}@{}}
\toprule
& & \multicolumn{3}{c}{\textbf{OLMo~2} (1B $\to$ 13B)}
& \multicolumn{3}{c}{\textbf{Llama~3} (1B $\to$ 8B)}
& \multicolumn{3}{c}{\textbf{OPT} (125M $\to$ 13B)} \\
\cmidrule(lr){3-5}\cmidrule(lr){6-8}\cmidrule(l){9-11}
$T$ & Method & tok/s & $\times$AR & Accept length & tok/s & $\times$AR & Accept length & tok/s & $\times$AR & Accept length \\
\midrule
1.0 & AR & 42.87 & 1.00 & -- & 68.34 & 1.00 & -- & 47.14 & 1.00 & -- \\
 & SpecInfer~\citep{miao2024specinfer} & 62.96 & 1.47 & 2.59 & 71.72 & 1.05 & 2.88 & 77.12 & 1.64 & 1.92 \\
 & K-SEQ~\citep{sun2023spectr} & 63.76 & 1.49 & 2.66 & 72.83 & 1.07 & 2.97 & 79.89 & 1.69 & 2.05 \\
 & IS-LP~\citep{khisti2025multidraft} & 62.67 & 1.46 & 2.67 & 71.97 & 1.05 & 3.02 & 70.73 & 1.50 & 1.72 \\
 & QuotaAccept~(Ours) & \textbf{65.53} & \textbf{1.53} & \textbf{2.77} & \textbf{74.59} & \textbf{1.09} & \textbf{3.06} & \textbf{83.00} & \textbf{1.76} & \textbf{2.19} \\
\midrule
0.7 & AR & 42.88 & 1.00 & -- & 68.34 & 1.00 & -- & 47.14 & 1.00 & -- \\
 & SpecInfer & 62.77 & 1.46 & 2.59 & 72.58 & 1.06 & 2.93 & 84.01 & 1.78 & 2.21 \\
 & K-SEQ & 63.43 & 1.48 & 2.65 & 72.85 & 1.07 & 2.97 & 85.93 & 1.82 & 2.32 \\
 & IS-LP & 62.59 & 1.46 & 2.67 & 72.08 & 1.05 & 3.03 & 82.17 & 1.74 & 2.22 \\
 & QuotaAccept~(Ours) & \textbf{64.46} & \textbf{1.50} & \textbf{2.71} & \textbf{74.12} & \textbf{1.08} & \textbf{3.04} & \textbf{87.77} & \textbf{1.86} & \textbf{2.40} \\
\bottomrule
\end{tabular*}
\caption{End-to-end performance on SpecBench with a fixed $(4,2,1,1)$ draft tree.
Throughput (tok/s) includes prefill, and $\times$AR denotes speedup over target-only autoregressive decoding.
Accept length ($L$) is the mean number of draft tokens accepted per round. Bold marks the best result for each model pair and temperature.}
\label{tab:end-to-end}
\end{table*}

\begin{table*}[!t]
\centering\small
\setlength{\tabcolsep}{2pt}
\renewcommand{\arraystretch}{1.14}
\begin{tabular*}{\textwidth}{@{\extracolsep{\fill}}l*{4}{wc{30pt}@{\extracolsep{0pt}\hspace{2pt}}wc{35pt}@{\extracolsep{\fill}\hspace{7pt}}}c@{}}
\toprule
& \multicolumn{2}{c}{SpecInfer} & \multicolumn{2}{c}{K-SEQ}
& \multicolumn{2}{c}{IS-LP} & \multicolumn{2}{c}{QuotaAccept~(Ours)} & Optimal \\
\cmidrule(lr){2-3}\cmidrule(lr){4-5}\cmidrule(lr){6-7}\cmidrule(lr){8-9}\cmidrule(l){10-10}
Model pair & $\beta$ (\%) & Gap (pp) & $\beta$ (\%) & Gap (pp)
& $\beta$ (\%) & Gap (pp) & $\beta$ (\%) & Gap (pp) & $\boptimal$ (\%) \\
\midrule
OLMo~2 (1B $\to$ 13B) & 79.75 & 4.67 & 81.41 & 3.01 & \underline{83.10} & \underline{1.32} & \textbf{83.87} & \textbf{0.55} & 84.42 \\
Llama~3 (1B $\to$ 8B) & 71.80 & 3.50 & 73.13 & 2.18 & \underline{74.50} & \underline{0.80} & \textbf{75.02} & \textbf{0.29} & 75.31 \\
OPT (125M $\to$ 13B) & 81.48 & 7.61 & \underline{84.18} & \underline{4.90} & 70.50 & 18.58 & \textbf{87.97} & \textbf{1.11} & 89.08 \\
\bottomrule
\end{tabular*}
\caption{First-step acceptance on SpecBench with both models at $T=1.0$.
For each method, we report the probability $\beta$ of accepting one of $b=4$ independent candidates and the gap $\boptimal-\beta$ in percentage points (pp).
We average both over prompts before rounding. Bold and underline mark the best and second-best methods.}
\label{tab:node-gap}
\end{table*}

\paragraph{Implementation detail.}
Each round uses a fixed tree with branching factors $(4,2,1,1)$.
The draft model samples four root candidates independently and two continuations per candidate. Each continuation extends for two more steps, giving eight paths of length four.
After an acceptance, we retain all paths matching the accepted prefix.
We generate 64 tokens per prompt at batch size one on a single RTX~PRO~6000, with both models at $T=1.0$ or both at $T=0.7$.
Appendix~\ref{app:evaluation} describes the implementation and timing protocol.

\paragraph{Metrics.}
We divide the number of output tokens by total wall time, including prefill, to obtain throughput.
Accept length $L$ is the mean number of draft tokens accepted per round, excluding fallback and bonus tokens.
At each prompt's first node, we compare each method's acceptance probability $\beta$ with the optimal value $\boptimal$ in Eq.~\eqref{eq:beta-optimal} \citep{hu2025optimal}.

\subsection{Main results}\label{sec:main-results}

\paragraph{End-to-end performance.}
At $T=1.0$, QuotaAccept achieves the highest throughput and accept length on all three pairs (Table~\ref{tab:end-to-end}).
Compared with SpecInfer, it accepts 6.8\% more draft tokens per round on OLMo~2, 6.2\% more on Llama~3, and 13.8\% more on OPT.
Against the fastest baseline, K-SEQ, the gains in $L$ are 4.07\%, 3.04\%, and 6.48\%. The corresponding gains in end-to-end throughput are 2.77\%, 2.42\%, and 3.89\%.
All three paired 95\% confidence intervals for throughput gains exclude zero (Table~\ref{tab:paired}).

\paragraph{Optimality gap.}
Since QuotaAccept attains the sequential optimum (Theorem~\ref{thm:optimal}), $\boptimal-\bqa$ measures how much acceptance probability is lost by deciding sequentially.
At $T=1.0$, QuotaAccept comes closest to $\boptimal$ on all three model pairs (Table~\ref{tab:node-gap}).
Its mean gap is 0.55 percentage points on OLMo~2 and 0.29 on Llama~3, compared with 1.32 and 0.80 for IS-LP, the closest baseline on both pairs.
On OPT, the closest baseline is K-SEQ with a gap of 4.90 percentage points. QuotaAccept narrows this gap to 1.11.

\paragraph{Consistency check.}
Table~\ref{tab:node-gap} computes $\beta$ from each method's acceptance law.
To check that the implementations used in our runs attain these values and remain lossless, we call every verifier 1,000 times at each of the 480 first nodes, each time with four fresh candidates from $q$.
The measured acceptance rates match $\beta$ to within 0.06 percentage points, and none of the twelve $\chi^2$ tests of the emitted tokens against the target law rejects at the 1\% level (Table~\ref{tab:consistency}; details in Appendix~\ref{app:consistency}).

\begin{table}[!ht]
\centering\fontsize{8.3pt}{10pt}\selectfont
\setlength{\tabcolsep}{0.5pt}
\renewcommand{\arraystretch}{1.13}
\begin{tabular*}{\columnwidth}{@{\extracolsep{\fill}}lcccc@{}}
\toprule
Model & SpecInfer & K-SEQ & IS-LP & QuotaAccept \\
\midrule
OLMo~2 & $+0.04$ (0.19) & $+0.03$ (0.15) & $-0.04$ (0.32) & $-0.01$ (0.62) \\
Llama~3 & $-0.03$ (0.76) & $+0.02$ (0.37) & $-0.01$ (0.99) & $+0.00$ (0.42) \\
OPT & $+0.03$ (0.76) & $+0.06$ (0.80) & $+0.05$ (0.04) & $+0.01$ (0.59) \\
\bottomrule
\end{tabular*}
\caption{Consistency check at the 480 first nodes in Table~\ref{tab:node-gap} ($T=1.0$, $b=4$, 1,000 calls per verifier per node). Entries show empirical minus theoretical acceptance rates in percentage points. All 95\% intervals include zero. Parentheses give $p$-values from $\chi^2$ tests of emitted tokens against the target law.}
\label{tab:consistency}
\end{table}

\paragraph{Solver overhead.}
SpecInfer applies the standard speculative sampling rule recursively without a numerical solver.
K-SEQ solves for a shared scale $\gamma$, IS-LP solves a truncated linear program for pairwise selection, and QuotaAccept solves for position-specific thresholds $D_j$.
To estimate the overhead of using a solver during verification, we compare each method with SpecInfer on the same draft tree shape.
We divide the increase in mean verification time per round $\Delta t$ by the gain in accept length $\Delta L$ to obtain the extra time per additional accepted draft token (Table~\ref{tab:verifier-runtime}).

QuotaAccept adds 0.25, 0.32, and 0.25\,ms per round on OLMo~2, Llama~3, and OPT, respectively.
It has the lowest $\Delta t/\Delta L$ on all three pairs.
On OPT, it costs 0.02\,ms more per round than K-SEQ but doubles the gain in $L$ (0.27 vs.\ 0.13).
Each additional accepted token thus costs 0.93\,ms for QuotaAccept and 1.76\,ms for K-SEQ.

\suppressfloats[t]
\begin{table}[t]
\centering\fontsize{8.3pt}{10pt}\selectfont
\setlength{\tabcolsep}{1pt}
\renewcommand{\arraystretch}{1.13}
\begin{tabular*}{\columnwidth}{@{\extracolsep{\fill}}llrrrr@{}}
\toprule
& & \multicolumn{4}{c}{$T=1.0$} \\
\cmidrule(l){3-6}
Model & Method & Round & Decode & Total & $\Delta t/\Delta L$ \\
& & (ms) & (\%) & (\%) & (ms/token) \\
\midrule
OLMo~2 & K-SEQ & 0.52 & 0.99 & 0.92 & 4.39 \\
 & IS-LP & 1.56 & 2.93 & 2.73 & 18.15 \\
 & QuotaAccept~(Ours) & \textbf{0.46} & \textbf{0.88} & \textbf{0.82} & \textbf{1.39} \\
\midrule
Llama~3 & K-SEQ & 0.56 & 1.12 & 1.06 & 3.93 \\
 & IS-LP & 1.83 & 3.53 & 3.36 & 11.52 \\
 & QuotaAccept~(Ours) & \textbf{0.53} & \textbf{1.05} & \textbf{1.00} & \textbf{1.77} \\
\midrule
OPT & K-SEQ & \textbf{0.43} & \textbf{1.23} & \textbf{1.15} & 1.76 \\
 & IS-LP & 0.88 & 2.50 & 2.35 & -- \\
 & QuotaAccept~(Ours) & 0.45 & 1.28 & 1.19 & \textbf{0.93} \\
\bottomrule
\end{tabular*}
\caption{Solver overhead on SpecBench. Round reports full verification time per round. Decode and Total give its shares of decoding and end-to-end time. $\Delta t/\Delta L$ measures extra verification time per additional draft token accepted relative to SpecInfer. A dash indicates no gain in $L$. Bold marks column minima per model pair.}
\label{tab:verifier-runtime}
\end{table}

\subsection{Temperature ablation}\label{sec:ablations}

Lowering both temperatures to $0.7$ increases QuotaAccept's throughput on OPT by 5.75\%, from 83.00 to 87.77 tokens/s, while throughput drops by 1.63\% on OLMo~2 and 0.62\% on Llama~3.
On OPT, \mbox{K-SEQ} also speeds up, narrowing QuotaAccept's lead from 3.89\% to 2.14\%.
At $T=0.7$, the gains over K-SEQ are 1.61\% on OLMo~2 and 1.75\% on Llama~3.

On Llama~3 at $T=0.7$, IS-LP has a slightly smaller gap to $\boptimal$ than QuotaAccept (0.159 vs.\ 0.165 percentage points). Their accept lengths are 3.03 and 3.04 tokens per round, respectively.
QuotaAccept generates 2.84\% more tokens per second than IS-LP.

\section{Conclusion}

QuotaAccept treats each token's target probability as a quota shared across the checks in a candidate group.
Its position-specific thresholds preserve the target model's output distribution and maximize the probability of accepting a candidate among exact sequential verifiers.
Across three model pairs and two temperatures on SpecBench, QuotaAccept achieves the highest accept length and end-to-end throughput among the four verifiers.
Its advantage over K-SEQ comes primarily from completing generation in fewer rounds.

\FloatBarrier

\section*{Limitations}

Our guarantees for fixed draft trees may not extend to adaptive trees \citep{li2024eagle2,wang2025opttree}.
Maximizing acceptance at a single node does not guarantee faster generation.
The cost of drafting and verification can outweigh the savings from fewer target model passes \citep{yan2025decoding}.
Our measurements cover one tree shape, one GPU, batch size one, and one base seed.
The paired intervals quantify variation across prompts only.

\nocite{chen2025hawk,chen2026schemafill}
\nocite{zhang2024draftverify,he2024rest,li2024eagle,li2025eagle3,yang2026hawk,chen2024sequoia}
\nocite{thomas2026greedy,hu2024tree,weng2025traversal,cha2026layer,lin2026spectrgbv}
\bibliography{sections/qa_method_refs}

\clearpage
\appendix

\section{Setting}\label{app:notation}

All sums over $y$ run over the vocabulary $\Vocab$.
For $g\ge0$ on $\Vocab$, $\|g\|=\sum_y g(y)$, and $p(H)=\sum_{y\in H}p(y)$ for $H\subseteq\Vocab$.
Let $S=\{y:q(y)>0\}$; only tokens in $S$ can be candidates, and $r(y)$ is defined on $S$.
Since $\sum_y(p(y)-q(y))=0$, $\sum_y\pos{p(y)-q(y)}=\sum_y\pos{q(y)-p(y)}=\TV(p,q)$.

\paragraph{Sequential verifiers.}
The candidates $X_1,\dots,X_b$ are independent with law $q$, and the private randomness $U$ is independent of them.
A sequential verifier consists of decisions $\delta_j\in\{0,1\}$, each a function of $(X_1,\dots,X_j,U)$, and a fallback rule that assigns a law on $\Vocab$ to each value of $(X_1,\dots,X_b,U)$.
Let $T_j=\{\delta_1=\dots=\delta_{j-1}=0\}$ ($X_j$ is tested; $T_1$ is everything, $T_{b+1}$ means all are rejected) and $A_j=T_j\cap\{\delta_j=1\}$.
The events $A_1,\dots,A_b,T_{b+1}$ partition the space; the emitted token is $Z=X_j$ on $A_j$ and is drawn from the fallback law on $T_{b+1}$.
We write $c_j=\Pr(T_j)$, $m_j(y)=\Pr(A_j,X_j=y)$, $x=\Pr(T_{b+1})$ and $\beta=1-x$.

A verifier is \emph{history-free} if it is given by a table $a_j(y)\in[0,1]$ and a fixed fallback law $F$: with $u_1,\dots,u_b$ uniform on $[0,1]$ and $X_1,\dots,X_b,u_1,\dots,u_b$ independent, $\delta_j=1$ iff $u_j\le a_j(X_j)$, and the fallback token is drawn from $F$ independently of everything else.
QuotaAccept is history-free with the table \eqref{eq:accept} and $F=p'$ (any law if $\xqa=0$).

\begin{lemma}[History-free verifiers]\label{lem:app-hf}
For a history-free verifier define $\pi_1=1$ and $\pi_{j+1}=\pi_j\bigl(1-\sum_yq(y)a_j(y)\bigr)$.
Then $\Pr(T_j)=\pi_j$, $m_j(y)=\pi_j\,q(y)\,a_j(y)$, $x=\pi_{b+1}$, and the emitted token equals $y$ with probability $\sum_jm_j(y)+\pi_{b+1}F(y)$.
\end{lemma}

\begin{proof}
$T_j$ is determined by $(X_i,u_i)_{i<j}$, which is independent of $(X_j,u_j)$, so $\Pr(A_j,X_j=y)=\Pr(T_j)\,q(y)\,a_j(y)$ and $\Pr(T_{j+1})=\Pr(T_j)-\sum_y\Pr(A_j,X_j=y)$; induction gives the first three claims.
The fallback token is independent of $T_{b+1}$, which gives the last.
\end{proof}

\section{Thresholds}\label{app:thresholds}

Let $D^\circ=\min_{y\in S}r(y)\ge0$.
A token with $q(y)=0$ contributes $0$ to $\varphi$, so
\begin{equation}\label{eq:app-phi-r}
\varphi(D)=\textstyle\sum_{y\in S}q(y)\,\pos{D-r(y)} .
\end{equation}

\begin{lemma}[$\Psi$ and $\varphi$]\label{lem:app-psi}
For $0\le D\le D'$:
\begin{enumerate}
\item[(a)] $\varphi(D)=D-\Psi(D)=\sum_y\pos{D\,q(y)-p(y)}$ and $\sum_y\pos{p(y)-D\,q(y)}=1-\Psi(D)$;
\item[(b)] $0\le\varphi(D')-\varphi(D)\le D'-D$ and $0\le\Psi(D')-\Psi(D)\le D'-D$;
\item[(c)] $\Psi(0)=\varphi(0)=0$, $\Psi\le1$ and $\varphi(D)\ge D-1$;
\item[(d)] $\varphi(D)=0$ iff $D\le D^\circ$;
\item[(e)] $\varphi$ maps $[D^\circ,\infty)$ continuously and strictly increasingly onto $[0,\infty)$. Its inverse $\varphi^{-1}$ is continuous and strictly increasing, and $\varphi^{-1}(0)=D^\circ$, the largest zero of $\varphi$; for $t>0$, $\varphi^{-1}(t)$ is the only solution of $\varphi(D)=t$.
\end{enumerate}
\end{lemma}

\begin{proof}
(a) Use $\sum_yq(y)=\sum_yp(y)=1$ and $z-\min\{w,z\}=\pos{z-w}$.
(b) Each term $q(y)\pos{D-r(y)}$ in \eqref{eq:app-phi-r} is nondecreasing with slope at most $q(y)$; then use $\Psi=D-\varphi$.
(c) $\Psi(D)\le\sum_yp(y)=1$.
(d) Read off \eqref{eq:app-phi-r}.
(e) If $D^\circ\le D<D'$ and $D>D^\circ$, some $y\in S$ has $r(y)<D$, and its term in \eqref{eq:app-phi-r} grows by $q(y)(D'-D)>0$; if $D=D^\circ$, then $\varphi(D)=0<\varphi(D')$ by (d). So $\varphi$ is strictly increasing on $[D^\circ,\infty)$, and by (b), (c), (d) and the intermediate value theorem it maps this interval onto $[0,\infty)$. A solution of $\varphi(D)=t>0$ lies in $(D^\circ,\infty)$ by (d).
\end{proof}

\begin{lemma}[The threshold functions]\label{lem:app-Dj}
For $x\ge0$, the functions $D_j(x)$ of \eqref{eq:recursion} are continuous and strictly increasing for $j\le b$, and
\begin{align}
\varphi\bigl(D_j(x)\bigr)&=x+D_{j+1}(x),\label{eq:app-fp}\\
D_j(x)-D_{j+1}(x)&=x+\Psi\bigl(D_j(x)\bigr).\label{eq:app-c}
\end{align}
In particular $\Gamma(x)=x+\Psi(D_1(x))-1$.
\end{lemma}

\begin{proof}
Downward induction on $j$: $x\mapsto x+D_{j+1}(x)$ is continuous, strictly increasing and nonnegative, and $\varphi^{-1}$ is continuous and strictly increasing (Lemma~\ref{lem:app-psi}(e)).
\eqref{eq:app-fp} is $\varphi(\varphi^{-1}(t))=t$, and \eqref{eq:app-c} follows from $\varphi(D)=D-\Psi(D)$.
\end{proof}

\begin{proof}[Proof of Proposition~\ref{prop:thresholds}]
By Lemma~\ref{lem:app-Dj}, $\Gamma(x)=x+\Psi(D_1(x))-1$ is continuous and strictly increasing, and $\Gamma(0)\le0\le\Gamma(1)$ by Lemma~\ref{lem:app-psi}(c).
So $\Gamma$ has a unique root $\xqa\in[0,1]$, and $D_j=D_j(\xqa)$ satisfies \eqref{eq:thresholds} by \eqref{eq:app-fp} and $\Gamma(\xqa)=0$.

For the ordering, $c_j=D_j-D_{j+1}=\xqa+\Psi(D_j)$ by \eqref{eq:app-c}, which is positive if $\xqa>0$.
Let $\xqa=0$.
If $D^\circ=0$, then $D_j=\varphi^{-1}(0)=0$ for all $j$, contradicting $D_1-D_2=1$; so $D^\circ>0$.
Every $D_j$ ($j\le b$) is a value of $\varphi^{-1}$, so $D_j\ge D^\circ$, and $D^\circ q(y)\le p(y)$ for all $y$ gives $c_j=\Psi(D_j)\ge\Psi(D^\circ)=D^\circ>0$.
\end{proof}

\paragraph{The case $b=1$.}
The equations read $\varphi(D_1)=x$, $D_1=1$, so $\xqa=\varphi(1)=\TV(p,q)$, \eqref{eq:accept} is $a_1(y)=\min\{1,r(y)\}$, and \eqref{eq:fallback} is the normalised $\pos{p-q}$: the single-step rule.

\section{Proof of exactness}\label{app:exactness}

Let $x=\xqa$, $D_j=D_j(\xqa)$, $c_j=D_j-D_{j+1}>0$ and
\begin{align*}
\mu_j(y)={}&\min\{p(y),D_jq(y)\}\\
&-\min\{p(y),D_{j+1}q(y)\}.
\end{align*}

\begin{lemma}\label{lem:app-pieces}
$c_j\,q(y)\,a_j(y)=\mu_j(y)$ for all $j$ and $y$, with $a_j$ as in \eqref{eq:accept}.
\end{lemma}

\begin{proof}
Both sides vanish if $q(y)=0$.
Otherwise divide by $q(y)$: for $c=D_j-D_{j+1}>0$, $\min\{c,\pos{r-D_{j+1}}\}=\min\{r,D_j\}-\min\{r,D_{j+1}\}$, since both sides equal $r$ clamped to $[D_{j+1},D_j]$, minus $D_{j+1}$.
\end{proof}

\begin{proof}[Proof of Theorem~\ref{thm:exact}]
By \eqref{eq:thresholds} and $\varphi(D)=D-\Psi(D)$, $\Psi(D_j)=c_j-x$ for $j\le b$, and $\Psi(D_{b+1})=0$.
Hence $\|\mu_j\|=\Psi(D_j)-\Psi(D_{j+1})$ equals $c_j-c_{j+1}$ for $j<b$ and $c_b-x$ for $j=b$.
Apply Lemma~\ref{lem:app-hf}: if $\pi_j=c_j$, then $m_j=c_jqa_j=\mu_j$ by Lemma~\ref{lem:app-pieces}, so $\pi_{j+1}=c_j-\|\mu_j\|$, which is $c_{j+1}$ for $j<b$ and $x$ for $j=b$.
Since $\pi_1=1=c_1$, $X_j$ is tested with probability $c_j$, all candidates are rejected with probability $x$, and $\bqa=1-x=\Psi(D_1)$.

Summed over $j$, $\mu_j(y)$ telescopes to $\min\{p(y),D_1q(y)\}$.
By Lemma~\ref{lem:app-psi}(a), $\sum_y\pos{p(y)-D_1q(y)}=1-\Psi(D_1)=x$.
If $x>0$, the fallback contributes $x\,p'(y)=\pos{p(y)-D_1q(y)}$, and the two parts sum to $p(y)$.
If $x=0$, every $\pos{p(y)-D_1q(y)}$ is $0$, so $\min\{p(y),D_1q(y)\}=p(y)$.
\end{proof}

\section{Proof of optimality}\label{app:optimality}

\begin{lemma}[Constraints]\label{lem:app-constraints}
For every sequential verifier:
(a) $c_1=1$, $c_{j+1}=c_j-\|m_j\|$ for $j<b$, and $x=c_b-\|m_b\|$;
(b) $0\le m_j(y)\le c_j\,q(y)$;
(c) $\sum_jm_j(y)\le\Pr(Z=y)$.
\end{lemma}

\begin{proof}
(a) $T_{j+1}=T_j\setminus A_j$. (c) $Z=X_j$ on $A_j$.
(b) $T_j$ is determined by $(X_1,\dots,X_{j-1},U)$, which is independent of $X_j$, so $m_j(y)\le\Pr(T_j,X_j=y)=c_j\,q(y)$.
\end{proof}

\begin{lemma}[Suffix bound]\label{lem:app-suffix}
For an exact sequential verifier with $\Dbar_j=c_j+\dots+c_b$ and $\Dbar_{b+1}=0$:
(a) \eqref{eq:quota-bound} holds; (b) $\sum_{i\ge j}\|m_i\|=c_j-x$; (c) $\varphi(\Dbar_j)\le x+\Dbar_{j+1}$, which is \eqref{eq:suffix}.
\end{lemma}

\begin{proof}
(a) By Lemma~\ref{lem:app-constraints}(c) and exactness, $\sum_{i\ge j}m_i(y)\le p(y)$; by (b) of the same lemma, $\sum_{i\ge j}m_i(y)\le\Dbar_j\,q(y)$.
(b) Telescope Lemma~\ref{lem:app-constraints}(a).
(c) Sum (a) over $y$ and use (b): $c_j-x\le\Psi(\Dbar_j)$, and $c_j=\Dbar_j-\Dbar_{j+1}$.
\end{proof}

For QuotaAccept, $m_i=\mu_i$ (proof of Theorem~\ref{thm:exact}), whose sum over $i\ge j$ telescopes to $\min\{p,D_jq\}$, and $\Dbar_j=D_j$; so \eqref{eq:quota-bound} and \eqref{eq:suffix} hold with equality.

\begin{proof}[Proof of Theorem~\ref{thm:optimal}]
Let an exact sequential verifier have all-reject probability $x$, and suppose $x<\xqa$.
We show $\Dbar_j<D_j$ for $j=b,\dots,1$.
Put $\Dbar_{b+1}=D_{b+1}=0$ and assume $\Dbar_{j+1}\le D_{j+1}$.
By Lemma~\ref{lem:app-suffix}(c) and \eqref{eq:thresholds},
\[
\varphi(\Dbar_j)\le x+\Dbar_{j+1}<\xqa+D_{j+1}=\varphi(D_j),
\]
so $\Dbar_j<D_j$ because $\varphi$ is nondecreasing.
At $j=1$, summing Lemma~\ref{lem:app-suffix}(a) over $y$ and using (b) gives $1-x\le\Psi(\Dbar_1)\le\Psi(D_1)=1-\xqa$ (Theorem~\ref{thm:exact}), so $x\ge\xqa$, a contradiction.
Hence $\beta=1-x\le\bqa$, with equality for QuotaAccept.
\end{proof}

The argument covers history-dependent and randomised verifiers because Lemma~\ref{lem:app-constraints} does.

\section{Comparisons}\label{app:comparisons}

\paragraph{RRS.}
RRS keeps a residual $p^{(j)}$, $p^{(1)}=p$, accepts $X_j=y$ with probability $\min\{1,p^{(j)}(y)/q(y)\}$, and after a rejection sets $p^{(j+1)}=\pos{p^{(j)}-q}/t_j$ with $t_j=\sum_y\pos{p^{(j)}(y)-q(y)}$; the fallback is drawn from $p^{(b+1)}$.
It is history-free.
A tested candidate is rejected with probability $\sum_y\pos{q(y)-p^{(j)}(y)}=t_j$, so $\crrs_1=1$ and $\crrs_{j+1}=\crrs_j t_j$.
Once $\crrs_j=0$ later positions are never tested, and both sides of the identities below are read as $0$.
Let $\Errs_0=0$ and $\Errs_j=\crrs_1+\dots+\crrs_j$.

\begin{lemma}[RRS in threshold form]\label{lem:app-rrs}
For $j\le b+1$, $\crrs_j\,p^{(j)}(y)=\pos{p(y)-\Errs_{j-1}q(y)}$. Consequently:
(a) for $\crrs_j>0$, RRS accepts a tested $X_j=y$ with probability $\min\{1,\pos{r(y)-\Errs_{j-1}}/(\Errs_j-\Errs_{j-1})\}$, the ramp \eqref{eq:accept} on the band $[\Errs_{j-1},\Errs_j]$;
(b) $\crrs_{j+1}=1-\Psi(\Errs_j)$;
(c) RRS is exact and $\brrs=\Psi(\Errs_b)$.
\end{lemma}

\begin{proof}
Induction on $j$; for $j=1$ both sides are $p$.
If $\crrs_j>0$, then $\crrs_j\pos{p^{(j)}-q}=\pos{\pos{p-\Errs_{j-1}q}-\crrs_jq}=\pos{p-\Errs_jq}$, using $\pos{\pos{w}-z}=\pos{w-z}$ for $z\ge0$; the left side is $\crrs_{j+1}p^{(j+1)}$.
(a) Divide by $\crrs_jq(y)$.
(b) Sum the identity for $j+1$ over $y$ and use Lemma~\ref{lem:app-psi}(a).
(c) As in Lemma~\ref{lem:app-pieces}, position $j$ accepts $y$ with mass $\min\{p,\Errs_jq\}-\min\{p,\Errs_{j-1}q\}$; these telescope to $\min\{p,\Errs_bq\}$, and the fallback adds $\crrs_{b+1}p^{(b+1)}=\pos{p-\Errs_bq}$.
\end{proof}

Since $\Errs_j$ increases with $j$, the RRS bands move up, while those of QuotaAccept move down.

\paragraph{K-SEQ.}
K-SEQ \citep{sun2023spectr} accepts every tested $X_j=y$ with probability $\min\{1,p(y)/(\gamma q(y))\}$ for a constant $\gamma\ge1$.
A tested candidate is accepted with probability $\lambda_\gamma=\Psi(\gamma)/\gamma$, independently of the past, so all candidates are rejected with probability $(1-\lambda_\gamma)^b$, and token $y$ is accepted with total probability $\sigma_\gamma\min\{p(y),\gamma q(y)\}/\gamma$, where $\sigma_\gamma=\sum_{j=1}^b(1-\lambda_\gamma)^{j-1}$.
Since $\sigma_\gamma\lambda_\gamma=1-(1-\lambda_\gamma)^b$, a fallback law making K-SEQ exact exists iff $\sigma_\gamma\min\{p(y),\gamma q(y)\}\le\gamma p(y)$ for all $y$ (e.g.\ $\gamma=b$); we call such $\gamma$ \emph{admissible}.
Then K-SEQ is a history-free exact sequential verifier with $\bkseq=1-(1-\lambda_\gamma)^b$.

\paragraph{Optimal acceptance probability.}
An exact verifier may condition $Z$ on all $b$ candidates subject to $Z\sim p$. Its acceptance probability is $\Pr(Z\in\{X_1,\dots,X_b\})$.
For every $H\subseteq\Vocab$, $Z$ is a candidate only if $Z\in H$ or some candidate lies outside $H$, so this probability is at most $p(H)+1-q(H)^b$.
The best value
\begin{equation}\label{eq:beta-optimal}
\boptimal=1+\min_{H\subseteq\Vocab}\bigl[p(H)-q(H)^b\bigr]
\end{equation}
is attained \citep{hu2025optimal}.
This bound applies to every exact sequential verifier since acceptance implies a match.

\begin{proposition}[Comparisons]\label{prop:comparisons}
For all $p$, $q$, $b$ and admissible $\gamma$, $\max\{\brrs,\bkseq\}\le\bqa\le\boptimal$.
For every $b\ge2$ each inequality can be strict.
\end{proposition}

\begin{proof}
The inequalities follow from Theorem~\ref{thm:optimal}, Lemma~\ref{lem:app-rrs}(c), the K-SEQ paragraph, and the last sentence before the proposition.

\emph{First inequality.}
Let $p=(\tfrac12,\tfrac12)$ and $q=(\kappa,1-\kappa)$ with $(1-\kappa)^b=\tfrac12$.
The verifier that accepts $X_j$ for $j<b$ iff $X_j=y_1$ and always accepts $X_b$ emits $y_1$ with probability $1-(1-\kappa)^b=\tfrac12$ and never falls back, so $\bqa=1$.
RRS rejects $X_1$ with probability $\tfrac12-\kappa$, after which every residual is the point mass at $y_1$, so $\brrs=1-(\tfrac12-\kappa)(1-\kappa)^{b-1}<1$.
For K-SEQ, $\lambda_\gamma<1$ for all $\gamma\ge1$ (as $\Psi\le1$, and $\Psi(1)=\tfrac12+\kappa$), so $\bkseq<1$.

\emph{Second inequality.}
Let $q=(\tfrac12,\tfrac14,\tfrac14)$ and $p=(1-2^{-b},\tfrac14 2^{-b},\tfrac34 2^{-b})$.
Then $p(H)\ge q(H)^b$ for all $H$: singletons and two-element sets containing $y_1$ are clear for $b\ge2$, and $\{y_2,y_3\}$ gives equality. So $\boptimal=1$.
Suppose an exact sequential verifier has $x=0$.
Let $N$ be the event that some candidate is $y_1$; $\Pr(N)=p(y_1)$, and since every emitted token is an accepted candidate, $\Pr(N\setminus\{Z=y_1\})=0$.
For $j<b$, the event $B_j$ that $X_j\ne y_1$ is accepted is independent of $X_b$, and $B_j\cap\{X_b=y_1\}\subseteq N\setminus\{Z=y_1\}$, so $\Pr(B_j)=0$.
Hence, up to null events, $Z=y_2$ iff $X_b=y_2$ and no earlier candidate is $y_1$, which has probability $\tfrac14 2^{-(b-1)}=2p(y_2)$, a contradiction.
So $\xqa>0$ and $\bqa<1=\boptimal$.
\end{proof}

\section{Computation}\label{app:computation}

Sort the distinct ratios $r(y)$, $y\in S$, as $\rho_1<\dots<\rho_M$ ($\rho_1=D^\circ$, $\rho_{M+1}=\infty$), and let $Q_k$, $P_k$ be the sums of $q$ and $p$ over the tokens with $r(y)\le\rho_k$, and $\Phi_k=\varphi(\rho_k)$.

\begin{lemma}\label{lem:app-pl}
(a) $\varphi=0$ on $[0,\rho_1]$ and $\varphi(D)=Q_kD-P_k$ on $[\rho_k,\rho_{k+1}]$.
(b) $\Phi_1=0$ and $\Phi_{k+1}=\Phi_k+Q_k(\rho_{k+1}-\rho_k)$, so the $\Phi_k$ increase.
(c) If $k(t)$ is the largest $k$ with $\Phi_k\le t$, then $\varphi^{-1}(t)=(t+P_{k(t)})/Q_{k(t)}$.
\end{lemma}

\begin{proof}
(a) and (b) follow from \eqref{eq:app-phi-r}. For (c), $D=(t+P_k)/Q_k$ lies on the piece $[\rho_k,\rho_{k+1})$ with $k=k(t)$ and solves $\varphi(D)=t$; since $D\ge\rho_1$, it is $\varphi^{-1}(t)$.
\end{proof}

\paragraph{Cost.}
Ratios, sort and prefix sums cost $O(V\log V)$ with $V=|\Vocab|$.
One $\varphi^{-1}$ is a binary search over the $\Phi_k$, $O(\log V)$, so one $\Gamma(x)$ costs $O(b\log V)$.
Bisection on $[0,1]$ keeps $\Gamma(x_{\mathrm{hi}})\ge0$, $x_{\mathrm{hi}}>0$ and $\xqa\in[x_{\mathrm{lo}},x_{\mathrm{hi}}]$, and reaches width $\epsilon$ in $\lceil\log_2(1/\epsilon)\rceil$ steps.
Each test needs $r(X_j)$ and two thresholds, $O(1)$.

\subsection{An exact variant for an approximate root}\label{app:approx}

Thresholds from an approximate root no longer satisfy $D_1-D_2=1$, and with the fallback \eqref{eq:fallback} the output law is in general not $p$.
Let $\tilde x\in(0,1]$ with $\Gamma(\tilde x)\ge0$ (e.g.\ $x_{\mathrm{hi}}$), $\tilde D_j=D_j(\tilde x)$, $\tilde c_j=\tilde D_j-\tilde D_{j+1}$ and $\eta=\Gamma(\tilde x)=\tilde c_1-1\ge0$.
The variant uses \eqref{eq:accept} with $\tilde D_j$ in place of $D_j$, and the fallback
\begin{equation}\label{eq:app-fallback-approx}
\tilde p'(y)=\bigl(\eta\,p(y)+\pos{p(y)-\tilde D_1q(y)}\bigr)/\tilde x .
\end{equation}

\begin{proposition}[Approximate root]\label{prop:app-approx}
The variant is an exact sequential verifier, and its acceptance probability $\tilde\beta$ satisfies $1-\tilde x\le\tilde\beta\le\bqa$. If $\tilde x$ is the right end of a bisection interval of width at most $\epsilon$, then $\bqa-\tilde\beta\le\epsilon$.
\end{proposition}

\begin{proof}
By \eqref{eq:app-c}, $\tilde c_j=\tilde x+\Psi(\tilde D_j)>0$, so Lemma~\ref{lem:app-pieces} applies with tildes; the masses $\tilde\mu_j$ have $\|\tilde\mu_j\|=\tilde c_j-\tilde c_{j+1}$ ($j<b$) and $\tilde c_b-\tilde x$ ($j=b$).
By Lemma~\ref{lem:app-hf} and induction, $\pi_j=\tilde c_j/\tilde c_1$, position $j$ accepts $y$ with mass $\tilde\mu_j(y)/\tilde c_1$, and all are rejected with probability $\tilde x/(1+\eta)$.
The numerator of \eqref{eq:app-fallback-approx} is nonnegative with mass $\eta+1-\Psi(\tilde D_1)=\tilde x$, so $\tilde p'$ is a law, and the output law is
\[
\frac{\min\{p,\tilde D_1q\}+\pos{p-\tilde D_1q}+\eta p}{1+\eta}=p .
\]
Finally $\tilde\beta=1-\tilde x/(1+\eta)\ge1-\tilde x$, $\tilde\beta\le\bqa$ by Theorem~\ref{thm:optimal}, and $\tilde x\ge\xqa$ since $\Gamma$ is increasing, so $\bqa-\tilde\beta\le\tilde x-\xqa$.
\end{proof}

\subsection{Deciding tests from bounds}\label{app:lazy}

Fix $p$, $q$ and $b\ge2$; for $b=1$ the thresholds are $D_1=1$, $D_2=0$ and need no computation.
For $t\ge0$ we use $\varphi^{-1}(t)=\max\{D\ge0:\varphi(D)\le t\}$, which agrees with Lemma~\ref{lem:app-psi}(e), and the same definition for the bounding pairs below.
By Proposition~\ref{prop:thresholds} and since $D_j-D_{j+1}$ is a test probability (Theorem~\ref{thm:exact}), $0<D_j\le b-j+1\le b$.

\paragraph{Bounding pairs.}
Partition $S$ into buckets; for a bucket $B$ let $P_B=p(B)$, $Q_B=q(B)$, and let a finite interval $[\ell_B,u_B]$ contain $r(y)$ for all $y\in B$ (e.g.\ the smallest and largest ratio in $B$).
Let $P_\infty=p(\Vocab\setminus S)$.
The \emph{lower pair} $(p^-,q^-)$ has one token $(P_B,Q_B)$ per bucket and one token $(P_\infty,0)$.
The \emph{upper pair} $(p^+,q^+)$ also has $(P_\infty,0)$; a bucket with $\ell_B<u_B$ and $\ell_B<b+2$ becomes the two tokens $(\ell_Bq_B',q_B')$ and $(u_Bq_B'',q_B'')$, where $q_B'=(u_BQ_B-P_B)/(u_B-\ell_B)$ and $q_B''=Q_B-q_B'$, and every other bucket stays one token $(P_B,Q_B)$.
We write $\varphi^\pm$, $x^\pm$ for the functions and fallback probabilities of QuotaAccept on these pairs.
Computing all $P_B,Q_B,\ell_B,u_B$ is one pass over $\Vocab$, and for $m$ buckets the pairs have at most $2m+1$ tokens.

\begin{lemma}[Sandwich]\label{lem:app-sandwich}
Both are pairs of probability vectors, $\varphi^-\le\varphi$ on $[0,\infty)$ and $\varphi\le\varphi^+$ on $[0,b+2]$.
\end{lemma}

\begin{proof}
Since $\ell_BQ_B\le P_B\le u_BQ_B$, $0\le q_B'\le Q_B$, and $\ell_Bq_B'+u_Bq_B''=P_B$, so masses are preserved.
Let $\varphi_B(D)=\sum_{y\in B}\pos{Dq(y)-p(y)}$; tokens outside $S$ contribute nothing to any of the three functions.
First, $\pos{DQ_B-P_B}\le\varphi_B(D)$.
Second, $\varphi_B$ is convex, vanishes on $[0,\ell_B]$ and equals $DQ_B-P_B$ on $[u_B,\infty)$; the two-token function agrees with it there and is linear on $[\ell_B,u_B]$, so it is the chord of $\varphi_B$ and lies above it.
A bucket kept as one token in the upper pair either has $\ell_B=u_B$, where $\varphi_B(D)=\pos{DQ_B-P_B}$, or has $\ell_B\ge b+2$, where both functions vanish on $[0,b+2]$.
Sum over buckets.
\end{proof}

\begin{lemma}[Comparison]\label{lem:app-compare}
Let $(p_1,q_1)$ and $(p_2,q_2)$ be pairs, possibly on different vocabularies, with $\varphi_1\le\varphi_2$ on $[0,b]$.
Then $x_1\le x_2$ for QuotaAccept with $b$ candidates.
\end{lemma}

\begin{proof}
This is the argument of Theorem~\ref{thm:optimal}.
Let $D^{(i)}_j$ be the thresholds of pair $i$, all in $[0,b]$, and suppose $x_2<x_1$.
If $D^{(2)}_{j+1}\le D^{(1)}_{j+1}$, which holds for $j=b$, then $\varphi_1(D^{(2)}_j)\le\varphi_2(D^{(2)}_j)=x_2+D^{(2)}_{j+1}<x_1+D^{(1)}_{j+1}=\varphi_1(D^{(1)}_j)$, so $D^{(2)}_j<D^{(1)}_j$.
At $j=1$, $\Psi_1(D^{(2)}_1)=D^{(2)}_1-\varphi_1(D^{(2)}_1)\ge D^{(2)}_1-x_2-D^{(2)}_2=1-x_2>1-x_1=\Psi_1(D^{(1)}_1)$, contradicting $D^{(2)}_1<D^{(1)}_1$ and Lemma~\ref{lem:app-psi}(b).
\end{proof}

By Lemmas~\ref{lem:app-sandwich} and~\ref{lem:app-compare}, $x^-\le\xqa\le x^+$.
Set $D^\pm_{b+1}=0$ and, for $j=b,\dots,2$,
\begin{align*}
D^-_j&=(\varphi^+)^{-1}\bigl(x^-+D^-_{j+1}\bigr),\\
D^+_j&=\min\bigl\{b-j+1,\ (\varphi^-)^{-1}\bigl(x^++D^+_{j+1}\bigr)\bigr\},
\end{align*}
and $D^\pm_1=D^\pm_2+1$.

\begin{lemma}[Threshold intervals]\label{lem:app-brackets}
$D^-_j\le D_j\le D^+_j$ for $j=1,\dots,b+1$.
\end{lemma}

\begin{proof}
Backward induction from $j=b+1$; for $j=1$ use $D_1=D_2+1$.
Each $\varphi^{-1}$ is nondecreasing.
Upper end: $\varphi^-\le\varphi$ gives $\{D:\varphi(D)\le t\}\subseteq\{D:\varphi^-(D)\le t\}$, so $D_j=\varphi^{-1}(\xqa+D_{j+1})\le\varphi^{-1}(x^++D^+_{j+1})\le(\varphi^-)^{-1}(x^++D^+_{j+1})$, and $D_j\le b-j+1$.
Lower end: let $t=x^-+D^-_{j+1}\le1+b-j$ and $D^*=(\varphi^+)^{-1}(t)$.
Since $\varphi^+(D)\ge D-1$ by Lemma~\ref{lem:app-psi}(c), $D^*\le t+1\le b+2$, so $\varphi(D^*)\le\varphi^+(D^*)\le t$ and $D^*\le\varphi^{-1}(t)\le\varphi^{-1}(\xqa+D_{j+1})=D_j$.
\end{proof}

\paragraph{Deciding a test.}
Up to a null event, check $j$ accepts $X_j=y$ iff $r(y)>\tau_j(u_j)=(1-u_j)D_{j+1}+u_jD_j$: if $r(y)\ge D_j$ both sides accept, and otherwise $u_j<\pos{r(y)-D_{j+1}}/(D_j-D_{j+1})$ rearranges to this inequality.
As $\tau_j$ is nondecreasing in $D_j$ and $D_{j+1}$, the procedure accepts if $r(y)>\tau^+_j$, rejects if $r(y)\le\tau^-_j$, where $\tau^\pm_j=(1-u_j)D^\pm_{j+1}+u_jD^\pm_j$, and otherwise computes $\xqa$ and the $D_j$ (once per node) and applies \eqref{eq:accept}.
If all checks reject, it repeatedly draws $Y$ with probability proportional to $g=\pos{p-D^-_1q}$ and an independent uniform $u'$, and returns $Y$ if $u'g(Y)<f(Y)$, where $f=\pos{p-D_1q}$; it computes $D_1$ only if $u'g(Y)\ge\pos{p(Y)-D^+_1q(Y)}$.

\begin{proposition}[Bounds]\label{prop:app-lazy}
With the same candidates and uniforms $u_1,\dots,u_b$, the procedure almost surely accepts the same candidate as QuotaAccept or falls back on the same event, and the fallback token has law $p'$.
\end{proposition}

\begin{proof}
By Lemma~\ref{lem:app-brackets}, $\tau^-_j\le\tau_j(u_j)\le\tau^+_j$, so an early decision agrees with the exact one, and otherwise the exact one is used.
In the fallback, $\pos{p-D^+_1q}\le f\le g$, so each round returns $y$ with probability proportional to $g(y)\cdot f(y)/g(y)=f(y)$, which is rejection sampling from $f/\|f\|=p'$.
\end{proof}

\paragraph{Identical candidates.}
On near-deterministic nodes $\xqa$ can be of the order of floating-point rounding, so the intervals for $D_2,\dots,D_b$ stay wide and many tests remain undecided.
There, the remaining candidates are often a single repeated token, and the following shortcut decides the node.

\begin{lemma}[Last threshold]\label{lem:app-lastD}
$D_b\le1$. Hence, if $r(y)\ge\min\{1,D^+_b\}$, then $a_b(y)=1$.
\end{lemma}

\begin{proof}
Since $D_1\ge1$, Theorem~\ref{thm:exact} and Lemma~\ref{lem:app-psi}(a),(b) give $\xqa=1-\Psi(D_1)\le1-\Psi(1)=\varphi(1)$, and $\varphi(D_b)=\xqa$.
If $\varphi(1)>0$, Lemma~\ref{lem:app-psi}(e) gives $D_b=\varphi^{-1}(\xqa)\le\varphi^{-1}(\varphi(1))=1$.
If $\varphi(1)=0$, then $\xqa=0$ and $D_b=D^\circ\le1$, as $\sum_{y\in S}p(y)\le1=\sum_{y\in S}q(y)$.
Finally $a_b(y)=\min\{1,r(y)/D_b\}$ and $D_b\le\min\{1,D^+_b\}$.
\end{proof}

\emph{Shortcut:} if check $j$ is reached, $X_j=\dots=X_b=y$ and $r(y)\ge\min\{1,D^+_b\}$, accept $X_j$ without using $u_j,\dots,u_b$ (without bounding pairs, use $D_b$ in place of $D^+_b$; Lemma~\ref{lem:app-lastD} covers both).

\begin{proposition}[Shortcut]\label{prop:app-shortcut}
With the same candidates and uniforms, QuotaAccept with the shortcut, alone or with the procedure above, almost surely emits the same token as QuotaAccept and accepts in the same event; the accepted index can differ only within $\{j,\dots,b\}$.
In particular its output has law $p$ and its acceptance probability is $\bqa$, although it looks ahead at $X_{j+1},\dots,X_b$ and so is not sequential in the sense of Appendix~\ref{app:notation}.
\end{proposition}

\begin{proof}
Checks before $j$ are unchanged (Proposition~\ref{prop:app-lazy}).
When the shortcut fires at $j$, QuotaAccept accepts $y$ at one of the checks $j,\dots,b$: if checks $j,\dots,b-1$ reject, check $b$ accepts by Lemma~\ref{lem:app-lastD}.
\end{proof}

Within a tree, the node verifier still emits a token with law $p$ using only its children and its own randomness, so Lemma~\ref{lem:tree} still applies.
The shortcut can change which of several identical children is accepted, so per-position test frequencies (Theorem~\ref{thm:exact}) can change.
In floating point, $x^-$ and $x^+$ are the lower and upper ends of bisection brackets for the two pairs (the intervals only need $x^-\le\xqa\le x^+$, and $D^\pm_j$ are nondecreasing in $x^\pm$); we widen every interval outward by a margin that covers rounding, and fire the shortcut only if $p(y)\ge(1+10^{-12})\min\{1,D^+_b\}\,q(y)$, so rounding can only send a test to the exact solve.

\section{Tree verification}\label{app:tree}

A round starts from the committed sequence $h_0$.
The tree shape is fixed before drafting: node $\nu$ has $b_\nu\ge0$ children in a fixed order, every non-root node carries a token, and $h_\nu$ is $h_0$ followed by the tokens on the path to $\nu$.
We assume:
\begin{enumerate}
\item[(T1)] Given the tokens of all nodes that are not strict descendants of $\nu$, the children of $\nu$ are independent with law $q(\cdot\mid h_\nu)$; equal tokens stay separate children.
\item[(T2)] A visited node $\nu$ with $b_\nu\ge1$ runs a verifier that is exact for $p(\cdot\mid h_\nu)$, $q(\cdot\mid h_\nu)$, $b_\nu$, on its children in an order independent of their tokens (a random order is part of the node's randomness), with randomness independent of the tree and of other nodes. An accepted child is committed and visited next; otherwise the fallback is committed and the round ends.
\item[(T3)] A visited leaf commits one token drawn from $p(\cdot\mid h_\nu)$ with fresh randomness, and the round ends.
\item[(T4)] Given the new committed sequence, the next tree and its randomness are independent of earlier rounds.
\end{enumerate}

\begin{lemma}[Tree verification]\label{lem:tree}
Under (T1)--(T4), the committed sequence follows the target law.
\end{lemma}

We prove that every committed token, given the tokens committed before it, has law $p(\cdot\mid h)$; the chain rule then gives the lemma.

\begin{proof}
\emph{One node.}
For a node $\nu$ of some round, let $W_\nu$ be the token committed at $\nu$ when $\nu$ is visited (accepted child, fallback, or leaf draw), and let $\mathcal G_\nu$ consist of everything from earlier rounds, the tokens of the current tree outside the strict descendants of $\nu$, and the randomness at the strict ancestors of $\nu$.
(S1) Whether $\nu$ is visited, and $h_\nu$, are determined by $\mathcal G_\nu$: they depend only on the decisions at the ancestors, which use their children and their own randomness.
(S2) Given $\mathcal G_\nu$, the children of $\nu$ are i.i.d.\ $q(\cdot\mid h_\nu)$: by (T4) and (T2), given $h_0$ the earlier rounds, the current tree and the ancestors' randomness are independent, so conditioning on the first and last does not change the law given by (T1).
(S3) By (T2), the randomness at $\nu$ is independent of $\mathcal G_\nu$ and of the children.
So, given $\mathcal G_\nu$ on $\{\nu\text{ visited}\}$, the verifier at $\nu$ runs on $b_\nu$ i.i.d.\ candidates with independent randomness, and exactness (or (T3) at a leaf) gives
\begin{equation}\label{eq:app-tree-node}
\Pr(W_\nu=z\mid\mathcal G_\nu)=p(z\mid h_\nu)\quad\text{on }\{\nu\text{ visited}\}.
\end{equation}

\emph{The committed sequence.}
Let $Z_1,Z_2,\dots$ be the committed tokens after the prompt, and fix $t$, $h$ of length $t-1$ and $z$.
For a round $n$ and a node $\nu$ of its tree (a set that does not depend on the drafted tokens), let $B_{n,\nu}=\{\nu\text{ visited},\ h_\nu=h\}$.
Exactly one visited node has a prefix with $t-1$ tokens after the prompt, and $Z_t$ is committed there; so the $B_{n,\nu}$ are disjoint, their union is $\{Z_{<t}=h\}$, and $Z_t=W_\nu$ on $B_{n,\nu}$.
Since $B_{n,\nu}$ is determined by $\mathcal G_\nu$, \eqref{eq:app-tree-node} gives $\Pr(B_{n,\nu},W_\nu=z)=\Pr(B_{n,\nu})\,p(z\mid h)$, and summing over $(n,\nu)$,
\[
\Pr(Z_{<t}=h,\ Z_t=z)=\Pr(Z_{<t}=h)\,p(z\mid h). \qedhere
\]
\end{proof}

\section{Evaluation details}\label{app:evaluation}

\subsection{Prompts and models}

SpecBench draws its dialogue prompts from eight MT-Bench categories \citep{zheng2023judging}, giving 13 categories across the six tasks.
Translation uses WMT14 German--English \citep{bojar2014findings}, summarization uses CNN/DailyMail \citep{nallapati2016abstractive}, and mathematical reasoning uses GSM8K \citep{cobbe2021training}.
The two question answering tasks use Natural Questions \citep{kwiatkowski2019natural}.
For retrieval-augmented generation, each prompt already contains five passages retrieved by DPR \citep{karpukhin2020dense}.

The OLMo~2 pair uses the 1B (0425) and 13B (1124) Instruct checkpoints. The Llama pair uses Llama~3.2-1B-Instruct and Llama~3.1-8B-Instruct.
Both pairs use the target tokenizer's chat template with a generation prompt.
For the OPT-125M and OPT-13B base models, we prepend the beginning-of-sequence token to the raw prompt.
We normalize over 100,352 output logits for OLMo~2, 128,256 for Llama~3, and 50,272 for OPT, with no top-$k$ or nucleus filtering.
All methods generate exactly 64 tokens per prompt, ignoring end-of-sequence markers.

\subsection{Decoding and verification}

\paragraph{Draft tree.}
We fix the branching factors before drafting to isolate verification from adaptive stopping \citep{lu2024improving,huang2025specdecpp}.
The eight paths share four root draws. Each draw contributes one candidate, even when two draws give the same token.
After accepting a token, we pool the children of all matching branches in tree order. For example, if two root draws match the accepted token, the next group has four candidates.
This pooling extends the single-child traversal in Appendix~\ref{app:tree}. Conditional on all draws through the current depth and the decisions so far, the retained parents have the same prefix and their children are still independent draws from the same draft distribution. The group size is fixed by that history, so the one-node argument in Eq.~\eqref{eq:app-tree-node} applies to the pooled group.

\paragraph{Baseline implementations.}
SpecInfer starts each node with the target distribution and updates it using Eq.~\eqref{eq:single-accept} after a rejection.
For K-SEQ, we solve for a common scale $\gamma\in[1,b]$ at each node using
\[
1-(1-\lambda_\gamma)^b=\gamma\lambda_\gamma,\qquad
\lambda_\gamma=\Psi(\gamma)/\gamma.
\]
The GPU solver sorts the ratios $p(y)/q(y)$ and uses cumulative masses to locate the interval containing the root.
IS-LP uses a GPU implementation of pairwise selection \citep[Algorithm~2 and Remark~3]{khisti2025multidraft}.
For a pair with laws $u$ and $v$, we rank tokens by decreasing $p(y)-u(y)v(y)$ and solve the linear program over the top five tokens.
If either token falls outside this set, we select the higher-ranked token.
The winner of the tournament undergoes single-candidate verification.

\paragraph{QuotaAccept.}
We use the standard QuotaAccept (QA) rule for acceptance and fallback given in Eqs.~\eqref{eq:accept} and~\eqref{eq:fallback}.

\subsection{Timing and paired comparisons}\label{app:timing}

\begin{table*}[!t]
\centering\small
\setlength{\tabcolsep}{3pt}
\begin{tabular*}{\textwidth}{@{\extracolsep{\fill}}llrrr@{}}
\toprule
Model & $T$ & vs.\ SpecInfer & vs.\ K-SEQ & vs.\ IS-LP \\
\midrule
OLMo~2 & 1.0 & 4.08\, [2.74, 5.36] & 2.77\, [1.47, 4.04] & 4.56\, [3.33, 5.74] \\
 & 0.7 & 2.69\, [1.41, 4.01] & 1.61\, [0.42, 2.85] & 2.98\, [1.68, 4.31] \\
\midrule
Llama~3 & 1.0 & 4.00\, [2.90, 5.11] & 2.42\, [1.30, 3.58] & 3.65\, [2.43, 4.88] \\
 & 0.7 & 2.13\, [1.09, 3.21] & 1.75\, [0.73, 2.78] & 2.84\, [1.80, 3.91] \\
\midrule
OPT & 1.0 & 7.62\, [6.07, 9.23] & 3.89\, [2.41, 5.45] & 17.34\, [15.48, 19.20] \\
 & 0.7 & 4.47\, [2.70, 6.21] & 2.14\, [0.42, 3.87] & 6.82\, [4.93, 8.61] \\
\bottomrule
\end{tabular*}
\caption{QuotaAccept's relative gain in end-to-end throughput (\%) with paired 95\% bootstrap confidence intervals. We pair the methods by prompt within each model pair and temperature.}
\label{tab:paired}
\end{table*}

\begin{table*}[!t]
\centering\small
\setlength{\tabcolsep}{4pt}
\begin{tabular*}{\textwidth}{@{\extracolsep{\fill}}l*{6}{c}@{}}
\toprule
& \multicolumn{2}{c}{\textbf{OLMo~2}} & \multicolumn{2}{c}{\textbf{Llama~3}} & \multicolumn{2}{c}{\textbf{OPT}} \\
\cmidrule(lr){2-3}\cmidrule(lr){4-5}\cmidrule(l){6-7}
Method & $T=1.0$ & $T=0.7$ & $T=1.0$ & $T=0.7$ & $T=1.0$ & $T=0.7$ \\
\midrule
SpecInfer & 1.52 & 1.52 & 1.06 & 1.08 & 1.69 & 1.86 \\
K-SEQ & 1.54 & 1.53 & 1.08 & 1.08 & 1.76 & 1.90 \\
IS-LP & 1.51 & 1.51 & 1.07 & 1.07 & 1.54 & 1.81 \\
QuotaAccept~(Ours) & 1.59 & 1.56 & 1.11 & 1.10 & 1.83 & 1.95 \\
\bottomrule
\end{tabular*}
\caption{Decoding speedup over autoregressive decoding ($\times$AR) on SpecBench, excluding prefill. Table~\ref{tab:end-to-end} reports end-to-end speedup including prefill.}
\label{tab:timing-details}
\end{table*}

\paragraph{Hardware and software.}
We ran timed requests serially on one NVIDIA RTX~PRO~6000 Blackwell Workstation Edition with PyTorch~2.7.1 \citep{paszke2019pytorch}, CUDA~12.8, and Transformers~4.51.3 \citep{wolf2020transformers}.
We used BF16 weights, FP64 probability calculations, a static key--value cache, and the memory-efficient scaled dot-product attention backend.
Prefill ran eagerly and decoding used CUDA graphs.
We sampled GPU usage about every 150\,ms. No other observed compute process occupied 1\,GiB or more of GPU memory during any timed block.

\paragraph{Requests.}
Each model pair, temperature, and method received two untimed warm-up prompts.
For each subsequent prompt, we randomly permuted the order of the five methods. We derived a common seed for the five requests from base seed zero, the model pair, the temperature, and the prompt identifier.
We synchronized the GPU before and after each request.
AR prefills the entire prompt once. Each speculative method prefills the draft and target models once each, copies the caches across paths, and processes the last prompt token in the first decoding round.
Throughput counts only output tokens retained after truncation. Table~\ref{tab:timing-details} compares decoding speedups with prefill excluded. We compute accept length $L$ by dividing the total number of accepted draft tokens by the number of rounds, counting the complete final round even when the output is truncated.

\paragraph{Uncertainty.}
For Table~\ref{tab:paired}, we draw 2,000 bootstrap samples with replacement from the prompts for each model pair and temperature. We keep all five timings together for each sampled prompt.
For baseline $B$ and QuotaAccept, the percentage gain on a resample is
$100(\sum_i t_{B,i}/\sum_i t_{\mathrm{QA},i}-1)$,
where $t_{m,i}$ is the wall time for request $i$ under method $m$.
We report the 2.5th and 97.5th percentiles.
These intervals are pointwise and condition on the measured runs.

\paragraph{Measuring solver overhead.}
For Table~\ref{tab:verifier-runtime}, we sum the host wall time spent in the verifier over all visited nodes.
We include solver time, candidate selection, acceptance checks, fallback sampling, and internal synchronization.
We exclude model forward passes and add no synchronization at the verifier boundaries.
Dividing the sum by the number of rounds gives the mean verification time $t$ in milliseconds.
Dividing it by decoding time and end-to-end time gives the Decode and Total percentages, respectively.

Let $t_0$ and $L_0$ denote the SpecInfer means for the same model pair, temperature, and draft tree shape.
The difference $\Delta t=t-t_0$ measures the net change in verification time, including any change in the number of nodes visited per round.
We use unrounded means to compute
\[
\frac{\Delta t}{\Delta L}=\frac{t-t_0}{L-L_0},\qquad L>L_0.
\]
IS-LP on OPT takes longer than SpecInfer and accepts fewer draft tokens per round, so we omit the ratio for that comparison.

\subsection{Consistency of the implementations}\label{app:consistency}

We recompute the first-node laws $p$ and $q$ of all 480 prompts at $T=1.0$ with the decoding engine of our runs; the resulting theoretical values match Table~\ref{tab:node-gap} to within $3\times10^{-16}$.
At each node we then call every verifier 1,000 times on $b=4$ fresh i.i.d.\ candidates from $q$ and record whether it accepts and which token it emits.
Table~\ref{tab:consistency} reports the empirical acceptance rate, averaged over the 480 nodes, minus the theoretical value.
Its 95\% interval uses the binomial variance at each node; all twelve intervals contain zero.
To test the output law, we compare the emitted tokens at each node with $p$ over the eight most probable tokens and the remainder, merging cells with expected count below five, and pool the $\chi^2$ statistics over nodes.
None of the twelve tests rejects at the 1\% level; the smallest $p$-value, 0.04 for IS-LP on OPT, is unremarkable among twelve tests.

\end{document}